\documentclass{article} 
\usepackage{iclr2027_conference,times}

\usepackage{amsmath,amsfonts,bm}

\def\eqref#1{equation~\ref{#1}}

\def\1{\bm{1}}

\DeclareMathAlphabet{\mathsfit}{\encodingdefault}{\sfdefault}{m}{sl}
\SetMathAlphabet{\mathsfit}{bold}{\encodingdefault}{\sfdefault}{bx}{n}

\usepackage{hyperref}
\usepackage{url}

\usepackage{svg}
\usepackage{xspace}
\usepackage{gradient-text}
\usepackage[svgnames]{xcolor}
\usepackage{booktabs}
\usepackage{tabularx}
\usepackage{amsmath}
\usepackage{amssymb}
\usepackage{array}
\usepackage{bbm}
\usepackage{placeins}
\usepackage{float}
\usepackage{booktabs}
\usepackage{makecell}
\usepackage{amssymb}
\usepackage{xcolor}
\usepackage{enumitem}

\newcommand{\ours}{WAIT\xspace}
\title{Introspective Features for Failure Prediction in Vision-Language-Action Models}

\author{%
Ziyao Shangguan \quad Ann Song \quad Tesca Fitzgerald \\
Yale University \\
\texttt{ziyao.shangguan@yale.edu}
}

\iclrfinalcopy 

\newcommand{\openvlaoft}{OpenVLA-OFT\xspace}
\newcommand{\pizerofast}{\ensuremath{\pi_{0}\text{-FAST}}\xspace}
\newcommand{\pizerofive}{\ensuremath{\pi_{0.5}}\xspace}
\newcommand{\liberoten}{LIBERO-10\xspace}
\newcommand{\liberoplus}{LIBERO-Plus\xspace}

\newcommand{\sigM}{\mathcal{M}}
\newcommand{\sigO}{\mathcal{O}}
\newcommand{\sigI}{\mathcal{I}}
\newcommand{\sigA}{\mathcal{A}}
\newcommand{\sigS}{\mathcal{S}}
\newcommand{\sigP}{\mathcal{P}}
\newcommand{\sigD}{\mathcal{D}}
\newcommand{\sigB}{\mathcal{B}}

\newcommand{\sigcos}{\operatorname{cos}}
\newcommand{\sigRMS}{\operatorname{RMS}}

\begin{document}

\maketitle
\addtocontents{toc}{\protect\setcounter{tocdepth}{-1}}

\begin{abstract}
    Existing approaches for failure prediction in VLAs rely on information derived from policy inputs, outputs, and latent representations. However, the predictive value of \textit{relationships} among internal signals (such as attention weights, value vectors, and hidden states) and their \textit{evolution} during execution remains underexplored. We hypothesize that these patterns can support early and accurate prediction of a VLA's eventual failure. To capture these patterns, we introduce \textbf{\ours} features, a set of hypothesis-driven introspective features organized around four categories: \textit{\underline{\textbf{W}}orld Sensitivity}, \textit{\underline{\textbf{A}}ttention--Attribution Agreement}, \textit{\underline{\textbf{I}}nternal Coordination}, and \textit{\underline{\textbf{T}}emporal Consistency}. We then learn temporal patterns over these features using episode-level outcome labels. Across three policy families and two LIBERO-based task settings, our models predict failures earlier and more accurately than existing methods and generalize to unseen tasks.
\end{abstract}
\section{Introduction}
\label{sec:introduction}

Robot policy failures can be costly and difficult to recover from. The scope of this challenge expands as robot learning moves toward generalist policies designed to operate across diverse tasks and environments. Recent vision-language-action (VLA) models have demonstrated increasingly broad capabilities, from simple pick-and-place tasks to performing extended household tasks in previously unseen environments \citep{pi05, OpenVLA}. Yet neither this breadth of capability nor strong benchmark performance ensures reliable execution \citep{SAFE, liberoplus}. While earlier failure prediction methods have often been developed and evaluated for individual tasks \citep{asking-for-help, FAIL-Detect}, generalist policies call for predictors that can operate across tasks without task-specific retraining \citep{SAFE}. Predicting eventual failure during execution could inform decisions about whether to stop, retry, initiate recovery, or request human assistance \citep{anomaly-detection, PAC-Bayes, Sirius-Fleet, sirius-runtime-monitor, INSIGHT}.

Existing approaches seek evidence of failure in policy observations, generated actions, and latent representations. Observation-based approaches detect departures from the distribution of successful executions \citep{FAIL-Detect, FIPER}. Such departures can provide warning signs, but unfamiliar observations don't necessarily mean eventual failure, particularly for policies designed to generalize beyond their training conditions. Other approaches estimate uncertainty in action generation \citep{INSIGHT, FIPER} or learn failure classifiers directly over model hidden states \citep{SAFE}. These methods assign a single failure score from observations, actions, or hidden states at each step. However, failure may first appear as a change in how internal signals relate to one another and to the observation, before any individual signal becomes unusual. The predictive value of explicitly characterizing such \textit{relationships} among internal model signals, and their \textit{evolution} during execution, remains underexplored.

In this paper, we introduce \textbf{\ours} features, a set of hypothesis-driven introspective features constructed from policy observations and actions together with internal signals, including attention weights, value vectors, hidden states, and gradient-based attribution signals. These features characterize relationships among these quantities across modalities, layers, heads, and execution steps, and are organized around four categories: \textit{\textbf{\underline{W}}orld Sensitivity}, \textit{\textbf{\underline{A}}ttention--Attribution Agreement}, \textit{\textbf{\underline{I}}nternal Coordination}, and \textit{\textbf{\underline{T}}emporal Consistency}. We train GRU predictors to learn temporal patterns over sequences of \ours features using only episode-level outcome labels. Across \pizerofast~\citep{pi0fast}, \pizerofive~\citep{pi05}, and \openvlaoft~\citep{openlva-oft}, our approach predicts failures earlier and more accurately than existing methods and generalizes to tasks unseen during predictor training. \\

In summary, our contributions are:
\begin{itemize}[leftmargin=*]
    \itemsep 0em

    \item We formulate four hypotheses about differences in the internal processing patterns of successful and failing VLA executions and introduce \textbf{\ours} features to characterize these patterns.

    \item We train GRU predictors to learn temporal patterns over sequences of \ours features using episode-level outcome labels to predict failure from partial rollouts.

    \item We conduct comprehensive evaluations across three VLA policy families, two LIBERO-based task settings, and both seen and unseen tasks. Using both threshold-independent and threshold-based metrics, we show that our approach predicts failures \textit{earlier} and \textit{more accurately} than existing methods and generalizes to \textit{unseen} tasks.

    \item We analyze which complementary \ours features are needed for effective failure prediction, identifying compact, model-specific sets that capture most of the predictive performance. We also compare \ours features with the raw signals from which they are constructed and show that modeling relationships among signals improves failure prediction over using the raw signals directly.
\end{itemize}

\section{Related Work}
\label{sec:related_work}








\textbf{Failure prediction for robot policies.}
Existing approaches predict robot policy failures through out-of-distribution (OOD) detection, uncertainty estimation, or classifiers trained directly on model latent representations. OOD detection methods flag observations or embeddings that depart from the distribution seen during training or successful execution \citep{TaskDrivenOOD, PAC-Bayes}. 

FAIL-Detect \citep{FAIL-Detect} follows this approach, learning a density-based score from successful rollouts alone, and model-based monitors extend it by imagining future states in a learned world model and flagging those that appear risky \citep{sirius-runtime-monitor, Sirius-Fleet}. FIPER \citep{FIPER} raises an alarm when an embedding novelty score and the spread of sampled action chunks are jointly high, and Sentinel \citep{Sentinel} similarly monitors generative policies without failure data by measuring the temporal consistency of predicted action distributions. INSIGHT \citep{INSIGHT} learns which patterns of token-level predictive uncertainty precede failure in autoregressive VLAs. Classifier-based methods learn failure directly from labeled rollouts, for example by approximating a value function \citep{asking-for-help} or, as in SAFE \citep{SAFE}, by training a multitask failure detector on a VLA's hidden-state features.

A complementary line of work uses foundation models to recognize and explain failures once they occur \citep{REFLECT, AHA, anomaly-detection}.
These approaches draw on observations, action outputs, and latent representations as largely separate sources of evidence, each summarized by a single score or feature vector at each step.
However, the predictive value of relationships among internal signals and their evolution during execution remains underexplored.




\textbf{Internal signals in large models.}
We explore failure-predictive signals inspired by interpretability research on transformers.
Attention analyses show that heads specialize in linguistic and cross-modal relations \citep{clark-etal-2019-bert, li-etal-2020-bert-vision, Voita2019Heads}, and norm-based analyses show that value vectors must be considered alongside attention weights \citep{kobayashi-etal-2020-attention}.
Gradient-based attribution methods estimate input influence directly \citep{Simonyan14a, gradcam, ancona2018towards}, and attention weights often disagree with such attribution estimates \citep{jain-wallace-2019-attention, Wiegreffe2019NotNot}.


Work on language and vision-language models further shows that internal states anticipate errors. Probes on hidden states predict whether a statement is true \citep{azaria-mitchell-2023-internal}, the geometry of internal embeddings indicates hallucination risk \citep{INSIDE}, the ratio of attention paid to context versus generated tokens detects contextual hallucinations \citep{LookbackLens}, and abnormal attention aggregation precedes hallucination in multimodal models \citep{Huang_2024_CVPR}.
These methods target single discrete predictions, whereas VLA failures develop gradually through closed-loop execution, so whether internal signals predict failures remains largely unexplored.

\section{Problem Formulation}
\label{sec:problem_formulation}

We consider a VLA policy executing a task over a rollout of \(T\) policy inference steps. The episode length \(T\) may vary depending on whether execution terminates early or reaches the maximum allowed number of steps. As shown in Figure~\ref{fig:signals}, at each step \(t \in \{1,\ldots,T\}\), the policy receives an observation \(O_t\), consisting of the base and wrist camera images, task prompt, and robot state, and predicts an action chunk \(A_t\). Each rollout has an episode-level outcome label \(y \in \{0,1\}\), where \(y=1\) indicates failure and \(y=0\) indicates success.

Our goal is to predict the eventual rollout outcome at each step \(t\) using only information available through that step. Let \(r_t\) denote the raw internal and attribution signals obtained at step \(t\), as shown in Figure~\ref{fig:signals}. We construct a vector of \ours features
\[
    x_t = \phi\!\left((O_s,A_s,r_s)_{s=1}^{t}\right)
    \in \mathbb{R}^{D},
\]
where \(d\) depends on the selected feature set. A recurrent predictor maps the feature sequence through step \(t\) to a failure score:
\[
    p_t = f_\theta(x_{\leq t}) \in [0,1].
\]
Only episode-level outcome labels are available, so the score at every step is supervised by the final outcome \(y\).

For threshold-based prediction, the failure score is converted into a binary prediction using a time-varying threshold \(\gamma_t\) calibrated on the designated calibration data:
\[
    \hat{y}_t = \mathbb{I}[p_t \geq \gamma_t].
\]
Our objective is to predict eventual failure as early and accurately as possible, including on tasks unseen during predictor training.
\section{Approach}
\label{sec:approach}

We construct hypothesis-driven relational features from signals obtained at each policy inference step and train Gated Recurrent Unit (GRU) predictors to learn temporal patterns over these features. We use \emph{raw signals} to refer to quantities collected directly from the VLA or derived from its computations before relational feature construction; we use \emph{features} to refer to the relationships we construct among these signals.

Our choice of raw signals is informed by prior work on how neural networks process inputs and how those inputs influence their predictions. Studies of attention show how models attend to language tokens and image regions \citep{clark-etal-2019-bert,li-etal-2020-bert-vision}. We collect \textit{attention weights} to examine how attention is distributed across inputs and how it changes during execution. We also collect \textit{value vectors}, which contain the information aggregated using these weights \citep{kobayashi-etal-2020-attention}. Following work on \textit{gradient-based attribution} \citep{Simonyan14a,ancona2018towards}, we compute gradients with respect to input embeddings and use them to estimate the contribution of each input token to a selected prediction score. We then construct features that compare these signals across modalities, layers, heads, and inference steps and evaluate how well their temporal patterns predict eventual task failure.

\subsection{Raw Signal Collection and Derivation}
\label{sec:signals}

\begin{figure}[t]
    \centering
    \includegraphics[width=\linewidth]{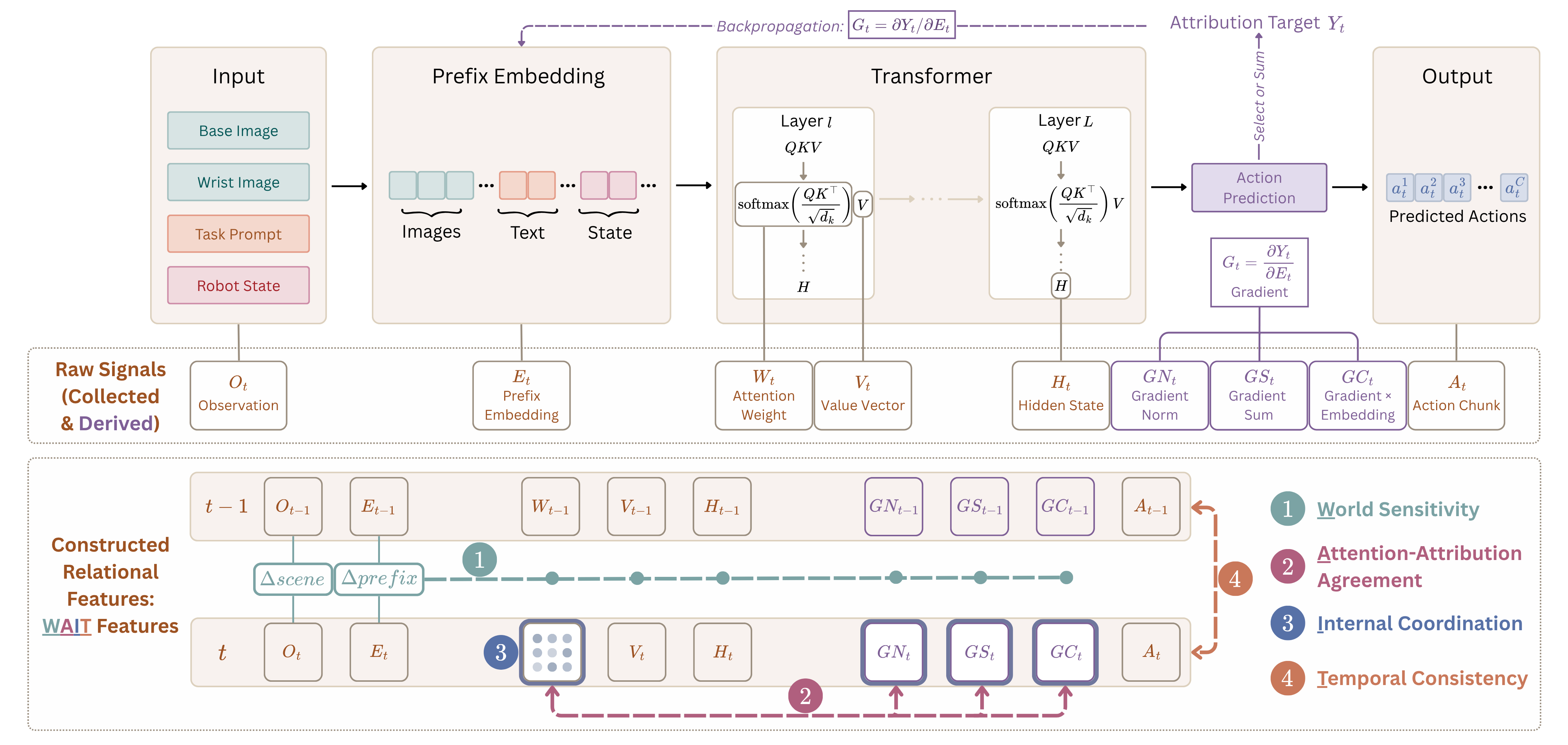}
    \caption{\textbf{Overview of WAIT feature construction.} At each policy inference step, we collect policy inputs, internal signals, and predicted action chunks, derive gradient-based attribution signals, and construct four categories of relational features that characterize relationships among signals and their changes across steps.}
    \label{fig:signals}
\end{figure}

\paragraph{Collected signals.} As shown in Figure~\ref{fig:signals}, at each policy inference step $t$, we record the \textbf{observation $O_t$}, \textbf{prefix embeddings $E_t$}, second- and penultimate-layer \textbf{attention weights $W_t^\ell$} and \textbf{value vectors $V_t^\ell$}, final-layer \textbf{hidden states $H_t$}, and \textbf{predicted action chunk $A_t$}. Prefix embeddings $E_t$ are the token representations of the observation $O_t$ supplied to the transformer backbone before action prediction. They include images and task prompt embeddings, together with state embeddings when the policy includes state in its prefix. Attention weights and value vectors correspond to $W$ and $V$ in the attention computation~\citep{attention_is_all_you_need}:
\begin{equation}
W=\operatorname{softmax}\left(\frac{QK^\top}{\sqrt{d_k}}\right),
\qquad
\operatorname{Attention}(Q,K,V)=WV.
\end{equation}
We denote the recorded attention weights and value vectors by $W_t^{\ell,h}$ and $V_t^{\ell,h}$, where $\ell$ and $h$ index the layer and attention head, respectively.

\paragraph{Derived attribution signals.}
At each policy inference step, we select a scalar
attribution target $Y_t$ from the action prediction.
For \pizerofast, $Y_t$ is the logit of the first
selected action token. For \pizerofive, it is the
sum of the predicted action velocities at the first
flow-matching step. For \openvlaoft, it is the sum
of the normalized predicted actions. We compute the
\textbf{embedding gradient $G_t$} of $Y_t$ with
respect to the prefix embeddings $E_t$:
\begin{equation}
G_t(j,c)
=
\frac{\partial Y_t}{\partial E_t(j,c)},
\end{equation}
where $j$ indexes a token and $c$ indexes an
embedding dimension. The gradient follows the
computation through the policy from the prefix
embeddings to the attribution target and measures
the sensitivity of $Y_t$ to each embedding component.

We derive two token-level attribution signals by
taking the norm and signed sum of the embedding
gradient over embedding dimensions, producing the
\textbf{embedding gradient norm $GN_t$} and
\textbf{embedding gradient sum $GS_t$}:
\begin{equation}
\operatorname{GN}_t(j)
=
\sqrt{\sum_c G_t(j,c)^2},
\qquad
\operatorname{GS}_t(j)
=
\sum_c G_t(j,c).
\end{equation}
We use $\lvert\operatorname{GS}_t(j)\rvert$ when
comparing token attribution values. We also derive
a \textbf{Grad-CAM-style attribution $GC_t$} by
combining each token's gradient with its embedding
and retaining the signed result~\citep{gradcam}:
\begin{equation}
\operatorname{GC}_t(j)
=
\sum_c G_t(j,c)E_t(j,c).
\end{equation}
Each of $\operatorname{GN}_t$, $\operatorname{GS}_t$,
and $\operatorname{GC}_t$ assigns an attribution
value to every image, task, or state token. Together
with the collected internal signals, these attribution
signals constitute $r_t$ described in
Section~\ref{sec:problem_formulation}.

\subsection{Relational Feature Construction}
\label{sec:feature_construction}

Prior work examines relationships between neural network signals and
inputs, including comparisons between attention weights and
gradient-based attribution~\citep{jain-wallace-2019-attention} and
analyses of how input changes affect attribution
scores~\citep{ghorbani2018fragile}. Other studies examine structural
relationships within networks, including similarities among attention
heads~\citep{clark-etal-2019-bert} and the distinct information captured
across layers~\citep{tenney-etal-2019-bert}. These works motivate our
analysis of relationships among VLA signals across modalities, layers,
heads, and inference steps.

This subsection defines the feature construction mapping $\phi$ from
Section~\ref{sec:problem_formulation}. Many \ours features compare two
raw signals $r_i^a$ and $r_j^b$ using a comparison measure $d$:
\begin{equation}
d\left(r_i^a,r_j^b\right).
\end{equation}
For comparisons within the same inference step, $i=j=t$, and the two
arguments may represent different signal types, the same signal from
different layers, or the same signal from different attention heads.
For comparisons across consecutive inference steps, $i=t$ and
$j=t-1$. We use cosine similarity, top-$k$
intersection-over-union (IoU), Spearman correlation, and Wasserstein
distance as comparison measures.

Other features characterize changes in observations and prefix
embeddings, the distribution of attention and attribution across
modalities, the coherence of latent representations, and the
consistency of consecutive action chunks.

\paragraph{Hypotheses.}
We select signals and construct features according to four hypotheses
about differences between successful and failing executions.
(1) \textit{World Sensitivity} hypothesizes that they differ in how
changes in attention, attribution, and latent representations relate to
changes in visual observations and robot state
(Table~\ref{tab:signals_world}).
(2) \textit{Attention--Attribution Agreement} hypothesizes that they
differ in the correspondence between attention weights and attribution
values and in the agreement among attribution measures
(Table~\ref{tab:signals_agreement}).
(3) \textit{Internal Coordination} hypothesizes that they differ in how
attention and attribution are distributed across modalities, how value
representations align across modalities and layers, and how attention
patterns agree across heads and layers
(Table~\ref{tab:signals_relational}).
(4) \textit{Temporal Consistency} hypothesizes that they differ in the
consistency of attention and attribution across inference steps and in
the agreement between consecutive action predictions over overlapping
future control steps
(Table~\ref{tab:signals_temporal}).

\paragraph{Notation.}
Feature names use indices for signal type $s$, modality $m$, and
comparison measure $d$. The variant sets are:
\begin{align*}
\sigM &= \{\mathrm{base},\mathrm{wrist},
            \mathrm{task},\mathrm{state}\}, &
\sigO &= \{\mathrm{base},\mathrm{wrist},\mathrm{state}\},\\
\sigI &= \{\mathrm{base},\mathrm{wrist}\}, &
\sigB &= \{\mathrm{GC},\mathrm{GN},\mathrm{GS}\},\\
\sigA &= \sigB\cup\{\mathrm{W}\}, &
\sigS &= \sigA\cup\{\mathrm{V},\mathrm{H}\},\\
\sigP &= \{\{u,v\}:u,v\in\sigA,\ u\ne v\}, &
\sigD &= \{\mathrm{cos},\mathrm{IoU},
            \mathrm{Spearman},\mathrm{EMD}\}.
\end{align*}
Here, $\mathrm{EMD}$ denotes Wasserstein distance.
The notation $r^s_{t,m}$ denotes signal $s$ for modality $m$ at step
$t$. The quantity $z_{t,m}$ denotes the channel-averaged image for a
camera modality or the proprioceptive state for the state modality, and
$E_{t,m}$ denotes the corresponding modality-specific prefix
embeddings. The set $R_t$ contains the ten base-camera patches with the
largest change between steps $t-1$ and $t$.

The action chunk $A_t$ has length $C$, $e$ denotes the number of
actions executed between consecutive policy calls, and $\Delta O_t$
denotes the base camera image change.
The value $b^s_{t,m}$ is modality $m$'s share of the total attention or
attribution for signal $s$ at step $t$, while $c^s_{t,m}$ is its
centered log-ratio and $\mathbf{c}^s_t$ collects these log-ratios across
modalities. The indices $\ell_s$ and $\ell_d$ denote the second and
penultimate transformer layers, respectively.
The quantity $u_{t,\ell,h,m}$ is attention head $h$'s query-averaged
attention distribution over modality $m$ at layer $\ell$, and
$E_{\mathrm{norm}}$ denotes normalized entropy. Supported combinations
depend on the VLA model; a dash indicates that a feature has no
additional variant.

\begin{table}[t]
\centering
\caption{World sensitivity features.}
\label{tab:signals_world}
\footnotesize
\setlength{\tabcolsep}{3pt}
\renewcommand{\arraystretch}{1.2}
\begin{tabularx}{\linewidth}{@{}>{\raggedright\arraybackslash}p{.23\linewidth}>{\raggedright\arraybackslash}p{.20\linewidth}Xcc@{}}
\toprule
& & & \multicolumn{2}{c}{\textbf{Variants}}\\
\cmidrule(lr){4-5}
\textbf{Feature} & \textbf{Description} & \textbf{Formula}
& $s$ & $m$\\
\midrule
{\scriptsize\texttt{obs\_\allowbreak change}\_\allowbreak $\{m\}$}
& How much the observation changed
& $\operatorname{mean}|z_{t,m}-z_{t-1,m}|$
& --- & $\sigO$\\

{\scriptsize\texttt{prefix\_\allowbreak emb\_\allowbreak cos}\_\allowbreak $\{m\}$}
& How similar prefix embeddings are across steps
& $\sigcos(p_{t,m},p_{t-1,m})$
& --- & $\sigO$\\

{\scriptsize\texttt{sensitivity\_\allowbreak cos}\_\allowbreak $\{s,m\}$}
& How similar a signal is across steps
& $\sigcos(x^s_{t,m},x^s_{t-1,m})$
& $\sigS$ & $\sigM$\\

{\scriptsize\texttt{top\_\allowbreak changed\_\allowbreak region\_\allowbreak cos}\_\allowbreak $\{s,m\}$}
& Signal similarity where the image changed most
& $\sigcos(x^s_{t,m}[R_t],x^s_{t-1,m}[R_t])$
& $\sigS$ & $\{\mathrm{base}\}$\\
\bottomrule
\end{tabularx}
\end{table}
\begin{table}[t]
\centering
\caption{Temporal consistency features.}
\label{tab:signals_temporal}
\footnotesize
\setlength{\tabcolsep}{3pt}
\renewcommand{\arraystretch}{1.2}
\begin{tabularx}{\linewidth}{@{}>{\raggedright\arraybackslash}p{.23\linewidth}
>{\raggedright\arraybackslash}p{.20\linewidth}Xccc@{}}
\toprule
& & & \multicolumn{3}{c}{\textbf{Variants}}\\
\cmidrule(lr){4-6}
\textbf{Feature} & \textbf{Description} & \textbf{Formula}
& $s$ & $m$ & $d$\\
\midrule

{\scriptsize\texttt{replan\_\allowbreak raw}}
& Difference between overlapping action predictions
& $r_t=\sigRMS\!\left(A_{t-1}[e:C]-A_t[0:C-e]\right)$
& --- & --- & ---\\

{\scriptsize\texttt{replan\_\allowbreak relative}}
& Plan change relative to image change
& $\log\!\frac{r_t}{\Delta O_t+\epsilon}$
& --- & --- & ---\\

{\scriptsize\texttt{temporal}\_\allowbreak $\{d,s,m\}$}
& Signal comparison across steps
& $d(x^s_{t,m},x^s_{t-1,m})$
& $\sigA$ & $\sigM$ & $\sigD$\\

\bottomrule
\end{tabularx}
\end{table}
\begin{table}[t]
\centering
\caption{Attention--attribution agreement features.}
\label{tab:signals_agreement}
\footnotesize
\setlength{\tabcolsep}{3pt}
\renewcommand{\arraystretch}{1.2}
\begin{tabularx}{\linewidth}{@{}>{\raggedright\arraybackslash}p{.23\linewidth}
>{\raggedright\arraybackslash}p{.20\linewidth}Xccc@{}}
\toprule
& & & \multicolumn{3}{c}{\textbf{Variants}}\\
\cmidrule(lr){4-6}
\textbf{Feature} & \textbf{Description} & \textbf{Formula}
& Pair & $m$ & $d$\\
\midrule

{\scriptsize\texttt{agreement}\_\allowbreak $\{d,u,v,m\}$}
& Comparison between two signals
& $d(x^u_{t,m},x^v_{t,m})$
& $\{u,v\}\in\sigP$ & $\sigM$ & $\sigD$\\

\bottomrule
\end{tabularx}
\end{table}
\begin{table}[t]
\centering
\caption{Internal coordination features.}
\label{tab:signals_relational}
\footnotesize
\setlength{\tabcolsep}{3pt}
\renewcommand{\arraystretch}{1.2}
\begin{tabularx}{\linewidth}{@{}>{\raggedright\arraybackslash}p{.23\linewidth}
>{\raggedright\arraybackslash}p{.20\linewidth}Xccc@{}}
\toprule
& & & \multicolumn{3}{c}{\textbf{Variants}}\\
\cmidrule(lr){4-6}
\textbf{Feature} & \textbf{Description} & \textbf{Formula}
& $s$ & $m$ & $d$ / $\ell$\\
\midrule

{\scriptsize\texttt{attribution\_\allowbreak magnitude}\_\allowbreak $\{s,m\}$}
& How much a modality receives in absolute terms
& $a^s_{t,m}=\sum_{i\in m}|x^s_{t,i}|$
& $\sigB$ & $\sigM$ & ---\\

{\scriptsize\texttt{attribution\_\allowbreak share}\_\allowbreak $\{s,m\}$}
& What fraction of the total a modality receives
& $b^s_{t,m}=\frac{a^s_{t,m}}{\sum_{m'}a^s_{t,m'}}$
& $\sigB$ & $\sigM$ & ---\\

{\scriptsize\texttt{relative\_\allowbreak budget}\_\allowbreak $\{s,m\}$}
& How much a modality receives relative to others
& $c^s_{t,m}
=\log b^s_{t,m}
-\operatorname{mean}_{m'}\log b^s_{t,m'}$
& $\sigA$ & $\sigM$ & ---\\

{\scriptsize\texttt{budget\_\allowbreak change}\_\allowbreak $\{s\}$}
& How much the split across modalities changed
& $\|\mathbf{c}^s_t-\mathbf{c}^s_{t-1}\|_2$
& $\sigA$ & --- & ---\\

{\scriptsize\texttt{image\_\allowbreak text\_\allowbreak balance}\_\allowbreak $\{s\}$}
& How much images receive relative to text
& $\log\!\frac{
b^s_{t,\mathrm{base}}+b^s_{t,\mathrm{wrist}}
}{
b^s_{t,\mathrm{task}}
}$
& $\sigA$ & --- & ---\\

{\scriptsize\texttt{cross\_\allowbreak layer}\_\allowbreak $\{d,m\}$}
& Comparison between two layers
& $d(x^{\mathrm{W},\ell_s}_{t,m},
     x^{\mathrm{W},\ell_d}_{t,m})$
& $\{\mathrm{W}\}$ & $\sigM$ & $\sigD$\\

{\scriptsize\texttt{head\_\allowbreak agreement}\_\allowbreak $\{m\}$}
& How similarly attention heads distribute attention
& $\operatorname{mean}_{h<h'}
\sigcos(u_{t,h,m},u_{t,h',m})$
& $\{\mathrm{W}\}$ & $\sigM$ & ---\\

{\scriptsize\texttt{head\_\allowbreak concentration}\_\allowbreak $\{m,\ell\}$}
& How much attention falls on a few tokens
& $1-\operatorname{mean}_{h}
E_{\mathrm{norm}}(u^\ell_{t,h,m})$
& $\{\mathrm{W}\}$ & $\sigI$ & $\{\ell_s,\ell_d\}$\\

\bottomrule
\end{tabularx}
\end{table}

\subsection{Model Architecture and Training}
\label{subsec:model_architecture}

For each policy family and selected \ours feature set, we train a separate predictor. Let \(x_{i,t}\in\mathbb{R}^{d}\) denote the vector of selected features for episode \(i\) at policy inference step \(t\), where \(d\) depends on the feature set, and let
\[
X_i=(x_{i,1},\ldots,x_{i,T_i})
\]
denote the corresponding feature sequence. Each feature is constructed using only observations, predicted actions, and internal signals available through step \(t\). We retain at most the first 60 policy inference steps of each episode. The raw-signal analysis in Section~\ref{sec:analysis} uses the same predictor architecture and training procedure, replacing the \ours feature vector with a selected vector of raw signals.

\paragraph{Recurrent predictor.}
We standardize each input dimension using statistics computed from the training episodes and apply the same transformation to the corresponding test episodes. A single-layer, unidirectional gated recurrent unit (GRU) with 32 hidden units processes the standardized feature vectors \(\widetilde{x}_{i,t}\):
\begin{equation}
h_{i,t}
=
\mathrm{GRU}_{\theta}\!\left(
\mathrm{Dropout}(\widetilde{x}_{i,t}),h_{i,t-1}
\right),
\qquad
p_{i,t}
=
\sigma\!\left(w^\top h_{i,t}+b\right).
\end{equation}
The failure score \(p_{i,t}\) predicts the eventual episode outcome using information available through step \(t\).

\paragraph{Training objective.}
Each valid prefix is supervised by the episode-level outcome \(y_i\). We minimize class-weighted binary cross-entropy over all valid steps in a batch \(\mathcal{B}\):
\begin{equation}
\mathcal{L}
=
-\frac{1}{\sum_{i\in\mathcal{B}}T_i}
\sum_{i\in\mathcal{B}}
\sum_{t=1}^{T_i}
\left[
\omega y_i\log p_{i,t}
+
(1-y_i)\log(1-p_{i,t})
\right],
\end{equation}
where
\(\omega=N_{\mathrm{success}}/N_{\mathrm{failure}}\)
is computed from the training episodes.
\section{Evaluation}
\label{sec:evaluation}

In the following sections, we introduce the baselines
(\S\ref{sec:baselines}), describe the experimental setup
(\S\ref{sec:experimental_setup}), and present the main evaluation
results (\S\ref{sec:experiment_results}). We evaluate failure prediction
across three VLA policies, two LIBERO-based task settings, and tasks
seen and unseen during predictor training. Prediction timeliness is
analyzed separately in Section~\ref{sec:analysis}.

\subsection{Baselines}
\label{sec:baselines}

We compare our approach with four failure predictors that differ in
their supervision and policy inputs. \textbf{FAIL-Detect}
\citep{FAIL-Detect} fits a density model to successful executions and
uses its \texttt{logpZO} score to identify observations that are
unlikely under that model. We use \texttt{logpZO}, the most consistent
variant in the original work. \textbf{FIPER} \citep{FIPER} is also
trained without failure data and raises an alarm when both an
observation-novelty score and an action-uncertainty score exceed their
calibrated thresholds. \textbf{INSIGHT} \citep{INSIGHT} uses the
policy's token-level predictive uncertainty and episode-level outcome
labels to learn which uncertainty patterns precede failure.
\textbf{SAFE} \citep{SAFE} is trained on successful and failed rollouts
and predicts failure directly from the VLA's internal representations.

Table~\ref{tab:baseline_setup} in
Appendix~\ref{app:baselines:comparison} summarizes the original
evaluation setup of each method. Detailed architectures, inputs,
training configurations, and any departures from the original methods
are provided in Appendix~\ref{app:baselines}.

\subsection{Experiment Setup}
\label{sec:experimental_setup}

\paragraph{Policies, task settings, and baseline coverage.}
We evaluate our approach and the applicable baselines on rollouts from three VLA policies: \pizerofast~\citep{pi0fast}, \pizerofive~\citep{pi05}, and \openvlaoft~\citep{openlva-oft}. We use two LIBERO-based task settings: \liberoten~\citep{libero} and \liberoplus~\citep{liberoplus}. We exclude the language variations from \liberoplus because we identified corrupted task instructions in those variations.

Our approach, FAIL-Detect, and SAFE are evaluated on all three policies. FIPER requires repeated action-chunk samples at a fixed observation, expressed in end-effector coordinates; this requirement is satisfied only by \pizerofive in our evaluation. INSIGHT requires predictive distributions over discrete action tokens and is therefore evaluated only on \pizerofast. Methods evaluated on the same policy use the same test rollouts.

\paragraph{Data splits and training protocols.}
We evaluate both new rollouts from tasks represented during predictor training and rollouts from unseen tasks. Under the \textit{episode-random} protocol, complete episodes are randomly partitioned, allowing the same task identities to appear in the development and test data. Under the \textit{task-disjoint} protocol, task identities are partitioned so that test tasks are absent from predictor training, feature selection, model selection, and threshold calibration. Each \liberoplus variation is grouped with its corresponding original task.

We use 40 repeated splits for each protocol, with shared test partitions across methods. All steps from an episode remain in the same partition. We reserve 20\% of episodes for testing under the \textit{episode-random} protocol and two of the ten task identities under the \textit{task-disjoint} protocol. Our models use the remaining 80\% of the data for training, preprocessing, feature selection, and calibration. Each baseline retains its original data allocation and validation procedure, using either an 80:20 development:test split or a 60:20:20 training:validation:test split.

\paragraph{Threshold calibration.}
For evaluations under the baselines' original procedures, we retain their reported calibration methods: time-varying conformal thresholds for FAIL-Detect, FIPER, and SAFE, and a fixed threshold of 0.5 for INSIGHT. We additionally evaluate all five methods under a common calibration procedure. At each inference step, we select separate thresholds that maximize accuracy, failure-class F1, and balanced accuracy on the designated calibration data. We also calibrate thresholds on successful episodes to target an episode-level false-positive rate of 10\%. This operating point measures failure detection while limiting false alarms on successful episodes.

\paragraph{Evaluation metrics.}
Our primary threshold-independent metric is per-step AUROC. At each inference step \(t\), we compute AUROC from the continuous failure scores of test episodes that remain active at that step. We compute AUROC separately for each task and macro-average across tasks, then average the results over the 40 splits.

For threshold-based evaluation, we report accuracy, failure-class F1, and balanced accuracy. Failure is the positive class throughout. Per-step metrics include only episodes with an observation at the corresponding step. INSIGHT's step-level results are additionally evaluated under its reported protocol. We plot performance against policy inference step and average the results over the 40 splits.

\subsection{Experiment Results}
\label{sec:experiment_results}

We first evaluate a six-feature predictor constructed from the \ours
features with the highest training-set AUROC for each policy family.
This predictor is used for the main baseline comparison. The analyses
in Section~\ref{sec:analysis} subsequently examine individual feature
categories, complementary feature selection, and the effect of
feature-set size. Across both \textit{episode-random} and
\textit{task-disjoint} evaluation, our predictor achieves the strongest
per-step AUROC among the applicable baselines for most of the rollout.
We compare with SAFE, FAIL-Detect, FIPER, and INSIGHT wherever each
method is applicable.

\begin{figure}[ht]
    \centering
    \includegraphics[width=0.9\linewidth]{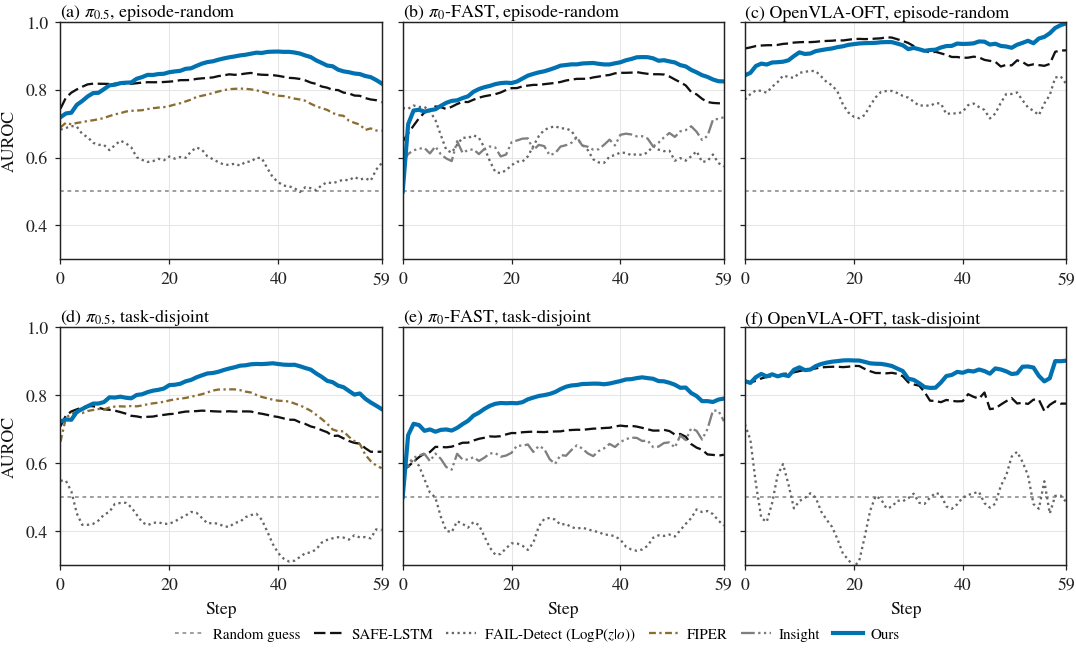}
    \caption{Per-step failure-prediction AUROC under episode-random
    (top) and task-disjoint (bottom) evaluation across three VLA
    policies. Our approach retains strong performance when evaluated
    on tasks unseen during predictor training.}
    \label{fig:baseline_generalization}
\end{figure}

\paragraph{Task-disjoint evaluation exposes generalization gaps.}
As shown in Figure~\ref{fig:baseline_generalization}, SAFE and
FAIL-Detect perform strongly on held-out episodes from tasks represented
during predictor training, but their AUROC decreases when test tasks
are excluded from predictor training. FAIL-Detect falls to approximately
chance performance or below for all three VLA policies. SAFE degrades
more moderately but still shows a substantial reduction, particularly
for \pizerofast. INSIGHT and FIPER are more stable in the settings where
they apply, while our approach maintains the strongest AUROC across
most of the rollout under task-disjoint evaluation. These results show
that failure patterns learned from familiar tasks do not necessarily
transfer to unseen task identities. Accuracy, failure-class F1, and
balanced accuracy are reported in Appendix~\ref{app:baseline_comp}.

\section{Analysis}
\label{sec:analysis}

\subsection{Compact Feature Set Analysis}
\label{sec:minimal_set}

We ask which compact set of \textit{complementary} features supports effective failure prediction for each VLA model. We use a fixed budget of six features to match the six-feature predictor in our main experiments, which selects the individually strongest features by training-set AUROC. This allows us to compare selection based on individual predictive performance with selection that accounts for interactions and complementary information among features. We use the task-disjoint 8:2 setting with 40 folds and the same GRU architecture as in our main experiments.

\paragraph{Candidate pool.}
We pool the features from all four categories. After merging equivalent features and removing redundant variants, the candidate pools contain 238 features for \pizerofive, 243 for \pizerofast, and 185 for \openvlaoft.

\paragraph{Starter features.}
From the candidate pool, we greedily select 30 starter features using the per-step training-set AUROC curves of single-feature GRUs per model. For fold $k$, we define the coverage score
\[
F_k(S)=\operatorname{mean}_t\left[\max_{f\in S}
\operatorname{AUROC}^{(k)}_f(t)\right],
\]
where $S$ is the current feature set and $\operatorname{AUROC}^{(k)}_f(t)$ is the training-set AUROC of feature $f$ at step $t$ in fold $k$. Starting from an empty set, at each round we add the feature that produces the largest increase in coverage, averaged across the 40 folds, until 30 features have been selected. This objective favors features that are predictive at different parts of the rollout, producing a starter pool with complementary temporal coverage.

\paragraph{Forward selection.}
Starting from an empty set, we construct an ordered sequence $f_1,\ldots,f_6$ using the 30 starter features. At step $k$, for every starter feature $c$ that has not been selected, we train a GRU on
\[
\{f_1,\ldots,f_{k-1},c\}
\]
in each of the 40 folds. We add the candidate with the highest mean training-set AUROC across folds and rollout steps, then repeat this process until six features have been selected. Retraining the GRU for every candidate at each step measures how much that candidate contributes when combined with the current set. The procedure therefore selects features that provide complementary predictive information, instead of selecting features only by their individual performance.

\begin{figure}[ht]
    \centering
    \includegraphics[width=\linewidth]{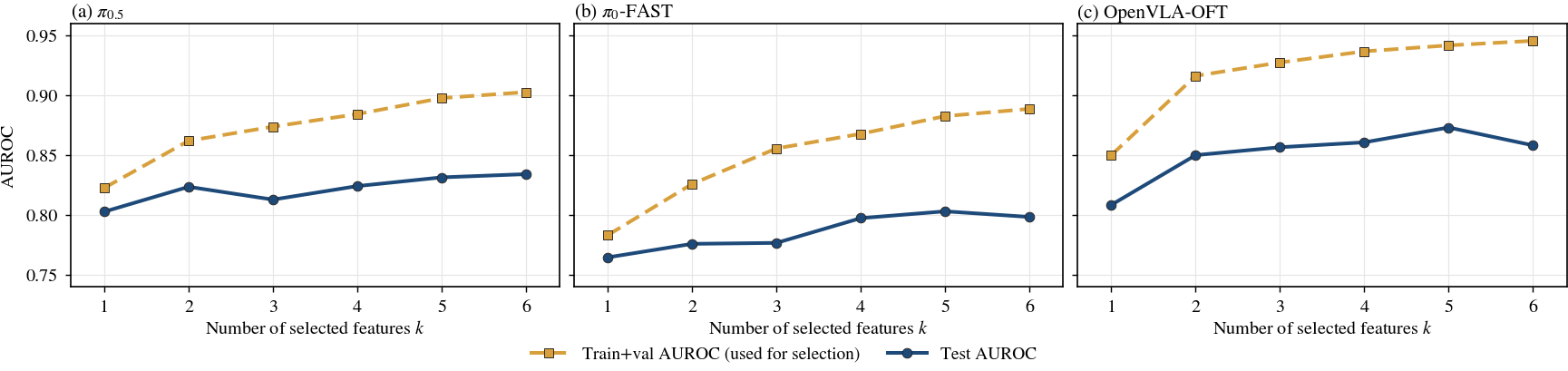}
    \caption{Failure-prediction performance as the forward-selected set grows from one to six features. Both lines show the mean AUROC across 40 folds.}
    \label{fig:minimal_k}
\end{figure}

\paragraph{Which compact features are selected?}
Table~\ref{tab:minimal_sets} in lists the six features selected for each VLA model. These model-specific sets show which signals provide complementary failure evidence within each architecture. Figure~\ref{fig:minimal_k} reports task-disjoint test AUROC as the set grows from one to six features. Most gains occur within the first few selected features. Our feature ablation analysis in Appendix~\ref{sec:feature_ablation} further shows that adding more signals yields diminishing returns and can slightly reduce performance. We use the compact six-feature sets for the below analysis, matching the feature budget of the original six-feature predictor.

\subsection{First-Detection Time Analysis}
\label{sec:first_detection}

We evaluate how early the predictor identifies eventual failures. Following FIPER~\citep{FIPER}, we define normalized first-detection time as
\[
\mathrm{DT}(\tau)
=
\frac{\min\{t:\hat{y}_t=1\}}{T},
\]
where $T$ is the episode length. As in FIPER, we compute this metric over correctly detected failure episodes; lower values indicate earlier detection. We calibrate thresholds on successful episodes to target episode-level false-positive rates (FPRs) of 5\%, 10\%, and 20\%, and report the mean and standard deviation over 40 task-disjoint folds. Table~\ref{tab:first_detection} shows that our predictor identifies failures early across all three VLA models. At the 10\% FPR threshold, the first alarm occurs after 13.1\%, 13.0\%, and 13.6\% of the rollout for $\pi_{0.5}$, $\pi_0$-FAST, and OpenVLA-OFT, respectively, earlier than every applicable baseline at its original operating point. Even at the stricter 5\% FPR threshold, our predictor is earliest for both $\pi$ models and remains close to the earliest baseline for OpenVLA-OFT. Prediction quality also remains strong across the rollout: Figure~\ref{fig:baseline_generalization} shows higher AUROC, while Appendix~\ref{app:baseline_comp} shows the strongest or near-strongest accuracy, F1, and balanced accuracy on both episode-random and task-disjoint splits. For each appendix metric, thresholds are optimized separately on non-test data for our method and every baseline. At our 10\% FPR threshold, successful episodes are above threshold for only 3.8\%, 3.4\%, and 9.6\% of their steps, respectively. Together, these results show that our predictor provides \textit{earlier} and \textit{more accurate} failure prediction across VLA architectures, including on tasks \textit{unseen} during predictor training, while limiting false alarms.

\begin{table}[ht]
\centering
\caption{Normalized first-detection time in correctly detected failure episodes. Our thresholds target episode-level false-positive rates (FPRs) of 5\%, 10\%, and 20\%; baselines use their original operating points. \textit{Lower} is earlier. Values are mean $\pm$ standard deviation over 40 task-disjoint folds.}
\label{tab:first_detection}
\scriptsize
\setlength{\tabcolsep}{3pt}
\renewcommand{\arraystretch}{1.15}
\resizebox{\linewidth}{!}{
\begin{tabular}{@{}lccccccc@{}}
\toprule
\textbf{VLA model}
& \textbf{Ours 5\% FPR}
& \textbf{Ours 10\% FPR}
& \textbf{Ours 20\% FPR}
& \textbf{SAFE}
& \textbf{FAIL-Detect}
& \textbf{INSIGHT}
& \textbf{FIPER} \\
\midrule
$\pi_{0.5}$
& $0.169 \pm 0.043$
& $0.131 \pm 0.038$
& $0.089 \pm 0.032$
& $0.214 \pm 0.142$
& $0.383 \pm 0.176$
& ---
& $0.476 \pm 0.104$ \\

$\pi_0$-FAST
& $0.131 \pm 0.050$
& $0.130 \pm 0.045$
& $0.118 \pm 0.048$
& $0.164 \pm 0.149$
& $0.276 \pm 0.172$
& $0.291 \pm 0.142$
& --- \\

OpenVLA-OFT
& $0.178 \pm 0.042$
& $0.136 \pm 0.035$
& $0.106 \pm 0.029$
& $0.169 \pm 0.145$
& $0.232 \pm 0.100$
& ---
& --- \\
\bottomrule
\end{tabular}
}
\end{table}

\subsection{Relational Features versus Raw Signals}
\label{sec:relational_contribution}

\begin{figure}[ht]
    \centering
    \includegraphics[width=\linewidth]{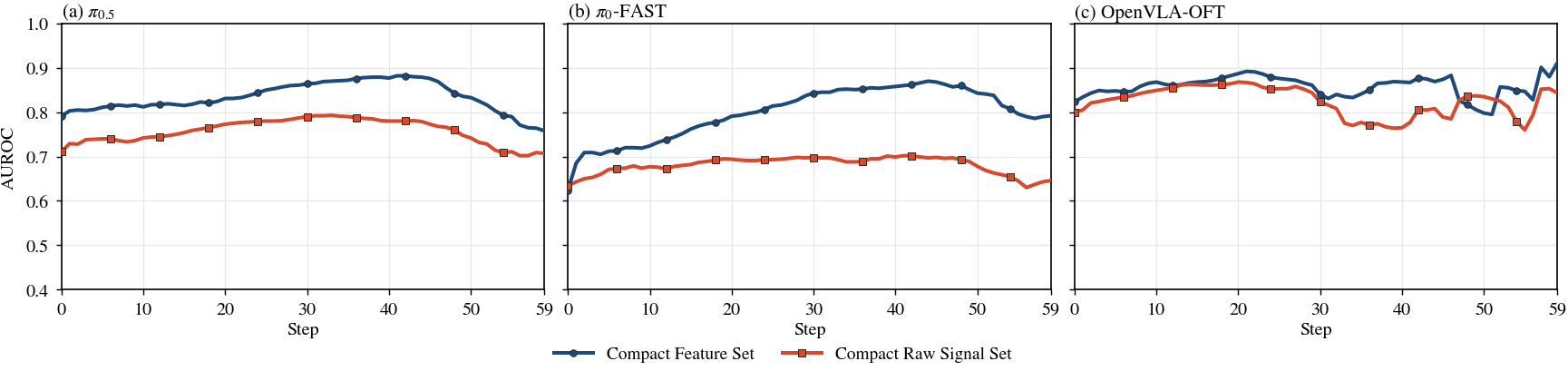}
    \caption{Per-step task-disjoint test AUROC for compact raw signal and relational feature sets. With the same GRU architecture, training procedure, and six-input budget, relational features provide stronger failure prediction across all three VLA models.}
    \label{fig:raw_vs_full}
\end{figure}

We compare the \textit{compact feature set} with a compact set of its \textit{underlying raw signals}. To construct the raw signal candidate pool, we collect the unique internal signals used by the 30 starter features described in Section~\ref{sec:minimal_set}. We then apply the same forward selection procedure to select six raw signals. The raw signal and feature predictors use the same GRU architecture, training procedure, and data splits. Figure~\ref{fig:raw_vs_full} shows that the compact feature set consistently outperforms the compact raw-signal set. The gap is largest for the two $\pi$ models and smaller but generally positive for OpenVLA-OFT. Since both predictors are optimized from the same underlying signals and GRU architecture, the improvement comes from explicitly constructing relationships among the signals, rather than from access to the raw signals alone.

\section{Conclusion}
\label{sec:conclusion}

We introduced \ours features, a set of hypothesis-driven introspective features that characterize \textit{World Sensitivity}, \textit{Attention--Attribution Agreement}, \textit{Internal Coordination}, and \textit{Temporal Consistency} for failure prediction during VLA execution. Using episode-level outcome labels, we train GRU predictors to learn temporal patterns over these features to predict eventual failure from partial rollouts. Across three VLA policy families and two LIBERO-based settings, our approach predicts failures earlier and more accurately than existing methods, including on tasks unseen during predictor training. First-detection analysis at controlled false-positive rates further demonstrates early prediction while limiting false alarms. Our analysis identifies compact, model-specific sets of complementary features that capture most of the predictive performance and shows that relational \ours features outperform the raw signals from which they are constructed. These results show that relationships among VLA signals provide useful evidence for early failure prediction that transfers to unseen tasks.

\bibliography{iclr2027_conference}
\bibliographystyle{iclr2027_conference}

\newpage
\appendix
\addtocontents{toc}{\protect\setcounter{tocdepth}{2}}
\renewcommand{\contentsname}{Appendix Contents}

\phantomsection
\hypertarget{toc}{}
\tableofcontents

\pagestyle{fancy}
\renewcommand{\headrulewidth}{0pt}
\fancyhead{}
\fancyfoot[L]{\hyperlink{toc}{Back to Table of Contents}}
\fancyfoot[R]{\hyperlink{firstpage}{Back to the First Page}}
\newpage
\section{Additional Analysis}
\label{app:additional_analysis}

\subsection{Compact Feature Sets}
\label{app:compact_feature_set}

\begin{table}[ht]
\centering
\caption{Compact feature sets selected for each VLA model. Features are listed in forward-selection order using the notation from Tables~\ref{tab:signals_world}--\ref{tab:signals_relational}.}
\label{tab:minimal_sets}
\footnotesize
\setlength{\tabcolsep}{3pt}
\renewcommand{\arraystretch}{1.2}
\begin{tabularx}{\linewidth}{
    @{}c
    >{\raggedright\arraybackslash}X
    >{\raggedright\arraybackslash}X
    >{\raggedright\arraybackslash}X@{}
}
\toprule
$\boldsymbol{k}$ &
\textbf{$\boldsymbol{\pi_{0.5}}$} &
\textbf{$\boldsymbol{\pi_0}$-FAST} &
\textbf{OpenVLA-OFT} \\
\midrule

1 &
{\scriptsize\texttt{attribution\_\allowbreak magnitude}\(_{\{\mathrm{GN},\mathrm{task}\}}\)} &
{\scriptsize\texttt{replan\_\allowbreak raw}} &
{\scriptsize\texttt{attribution\_\allowbreak magnitude}\(_{\{\mathrm{GN},\mathrm{base}\}}\)} \\

2 &
{\scriptsize\texttt{replan\_\allowbreak raw}} &
{\scriptsize\texttt{temporal}\(_{\{\mathrm{cos},\mathrm{W},\mathrm{task},\ell_d\}}\)} &
{\scriptsize\texttt{sensitivity\_\allowbreak cos}\(_{\{\mathrm{GN},\mathrm{base}\}}\)} \\

3 &
{\scriptsize\texttt{obs\_\allowbreak change}\(_{\{\mathrm{state}\}}\)} &
{\scriptsize\texttt{sensitivity\_\allowbreak cos}\(_{\{\mathrm{V},\mathrm{base},\ell_d\}}\)} &
{\scriptsize\texttt{relative\_\allowbreak budget}\(_{\{\mathrm{W},\mathrm{base},\ell_d\}}\)} \\

4 &
{\scriptsize\texttt{cross\_\allowbreak layer}\(_{\{\mathrm{cos},\mathrm{base}\}}\)} &
{\scriptsize\texttt{sensitivity\_\allowbreak cos}\(_{\{\mathrm{H},\mathrm{wrist}\}}\)} &
{\scriptsize\texttt{sensitivity\_\allowbreak cos}\(_{\{\mathrm{V},\mathrm{wrist},\ell_s\}}\)} \\

5 &
{\scriptsize\texttt{agreement}\(_{\{\mathrm{cos},\mathrm{W},\mathrm{GN},\mathrm{base},\ell_s\}}\)} &
{\scriptsize\texttt{sensitivity\_\allowbreak cos}\(_{\{\mathrm{V},\mathrm{wrist},\ell_s\}}\)} &
{\scriptsize\texttt{relative\_\allowbreak budget}\(_{\{\mathrm{W},\mathrm{task},\ell_s\}}\)} \\

6 &
{\scriptsize\texttt{agreement}\(_{\{\mathrm{cos},\mathrm{W},\mathrm{GN},\mathrm{wrist},\ell_d\}}\)} &
{\scriptsize\texttt{attribution\_\allowbreak magnitude}\(_{\{\mathrm{GS},\mathrm{state}\}}\)} &
{\scriptsize\texttt{attribution\_\allowbreak share}\(_{\{\mathrm{GS},\mathrm{base}\}}\)} \\

\bottomrule
\end{tabularx}
\end{table}

\subsection{Failure Signals and Predictive Uncertainty}
\label{app:uncertainty_analysis}

We use INSIGHT's learned help-trigger predictor as an operational proxy for policy uncertainty. An episode is considered flagged when INSIGHT raises a trigger in the majority of the 40 folds in which its task is held out. Table~\ref{tab:uncertainty_subsets} identifies 154 low-uncertainty failures and 121 high-uncertainty successes.

\begin{table}[ht]
\centering
\caption{Episode subsets defined using INSIGHT's uncertainty triggers.}
\label{tab:uncertainty_subsets}
\footnotesize
\setlength{\tabcolsep}{6pt}
\renewcommand{\arraystretch}{1.15}
\begin{tabular}{@{}lcc@{}}
\toprule
\textbf{Episode outcome} & \textbf{Majority flagged} & \textbf{Not flagged} \\
\midrule
Failure ($569$)
& $415$
& $\mathbf{154}$ (low-uncertainty failures) \\
Success ($2{,}067$)
& $\mathbf{121}$ (high-uncertainty successes)
& $1{,}946$ \\
\bottomrule
\end{tabular}
\end{table}

\begin{figure}[ht]
    \centering
    \includegraphics[width=\linewidth]{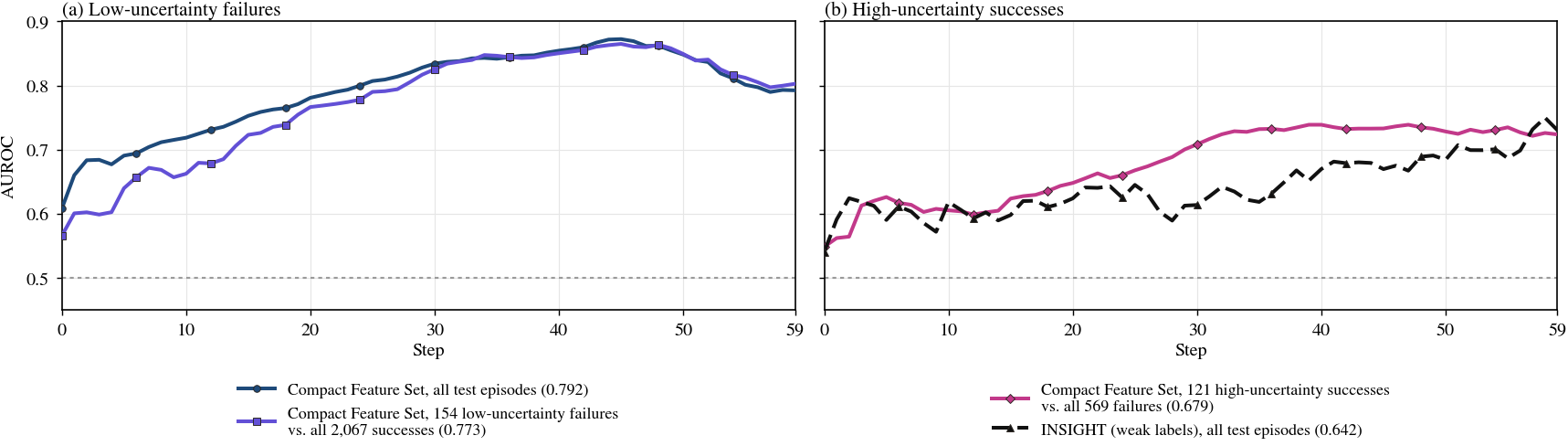}
    \caption{Task-disjoint test AUROC on \textit{low-uncertainty failures} and \textit{high-uncertainty successes}. INSIGHT triggers define the uncertainty subsets. The compact feature set predictor retains predictive power on both subsets, with reduced performance on these harder cases.}
    \label{fig:uncertainty_analysis}
\end{figure}

Figure~\ref{fig:uncertainty_analysis} evaluates the compact feature set predictor from Section~\ref{sec:minimal_set} on these subsets. Its performance on low-uncertainty failures is reduced during the early rollout but approaches its performance on all failures at later steps, showing that failure evidence remains when INSIGHT's uncertainty signal is absent. High-uncertainty successes are more difficult than the full test set, although the compact feature set predictor remains stronger than INSIGHT. These results show that uncertainty and our relational features capture overlapping but distinct failure evidence.

\subsection{Effect of Richer Raw Inputs}
\label{app:raw_signals_safe}

\begin{figure}[ht]
    \centering
    \includegraphics[width=\linewidth]{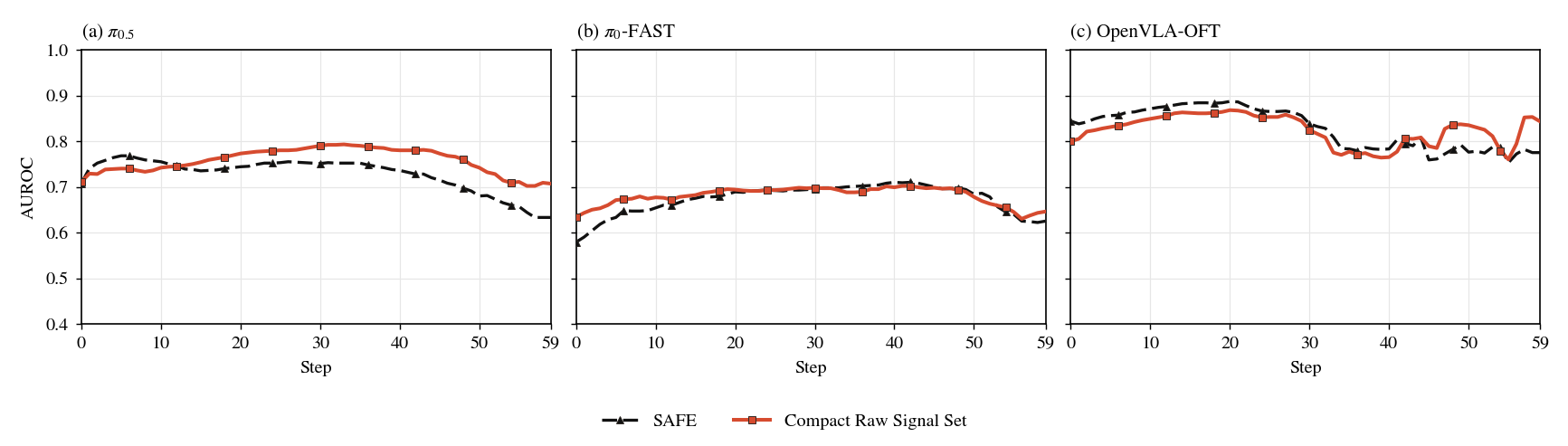}
    \caption{Per-step task-disjoint test AUROC for SAFE and the compact raw signal set predictor. Broader raw inputs provide a modest gain for $\pi_{0.5}$ and similar performance for $\pi_0$-FAST and OpenVLA-OFT.}
    \label{fig:raw_signals_safe}
\end{figure}

We compare SAFE with the compact raw signal set predictor described in Section~\ref{sec:relational_contribution}. SAFE uses a policy hidden state, whereas the compact raw signal set predictor selects six inputs from a broader pool containing attention weights, value vectors, hidden states, gradient-based attribution signals, and action outputs. Figure~\ref{fig:raw_signals_safe} shows a modest improvement for $\pi_{0.5}$ but similar performance for $\pi_0$-FAST and OpenVLA-OFT. Thus, expanding the available raw inputs alone provides limited gains and does not account for the improvement from our relational feature construction.

\subsection{Contribution of Internal Signals}
\label{app:internal_signal_ablation}

We evaluate how much predictive performance remains when features derived from attention, hidden states, and embedding gradients are removed. The resulting predictor retains only observation-change and action-consistency features and uses the same GRU architecture and task-disjoint evaluation as the compact feature-set predictor.

\begin{figure}[ht]
    \centering
    \includegraphics[width=\linewidth]{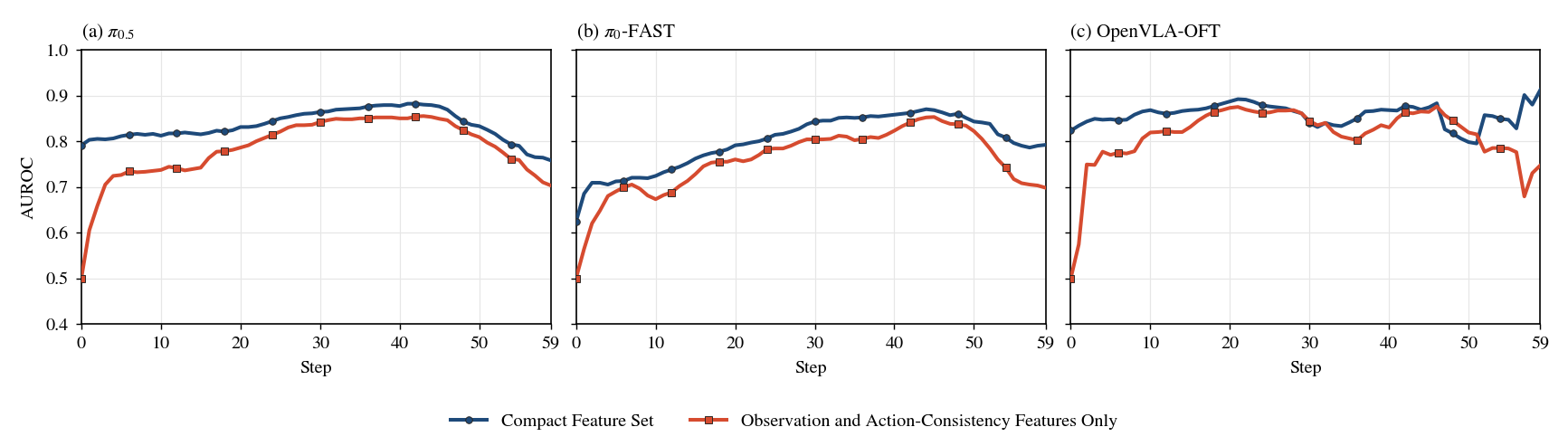}
    \caption{Per-step task-disjoint test AUROC for the compact feature set and a predictor restricted to observation-change and action-consistency features. Internal-signal features provide the largest gains early in the rollout.}
    \label{fig:internal_signal_ablation}
\end{figure}

Figure~\ref{fig:internal_signal_ablation} shows that removing the internal signal features causes the largest performance reduction at the beginning of the rollout across all three VLA models. The gap persists through the early rollout for $\pi_{0.5}$ and OpenVLA-OFT, while the observation- and action-only predictor recovers much of the performance at later steps. These results show that internal-signal relationships provide particularly useful evidence for early failure prediction.

\subsection{Feature Ablation Analysis}
\label{sec:feature_ablation}
To identify which features carry complementary failure evidence, we perform a backward-elimination ablation separately for each VLA model and each feature category. All experiments use the task-disjoint 8:2 setting with 40 folds, and each fold runs its own elimination chain independently and based on only training-set performance. Each chain starts from the 15 features of the category with the highest training-set AUROC. 
At each step we train a GRU on the current feature set and then measure how much each remaining feature contributes. We replace one feature at a time with an uninformative filler, either its training-set mean or zero, whichever hurts performance less, and re-score the trained model on the training data without retraining. The feature whose removal degrades performance the least is dropped, and we repeat until one feature remains. 
This gives, for every fold, an ordered elimination path from 15 features to 1, and a GRU trained at every set size ($3 \text{ models} \times 4 \text{ categories} \times 40 \text{ folds} \times 15 \text{ sizes} = 7{,}200$ GRUs). Through this ablation, we find that (i) each category's surviving features are complementary rather than redundant, except in Attention--attribution agreement, (ii) the specific surviving signals differ across VLA architectures while the high-level relationships are shared, and (iii) failure-prediction performance saturates after a handful of features.

\textbf{Which features provide complementary failure evidence within each category?}
Complementarity comes from features that measure different aspects of failure. In world sensitivity, $obs\_change\_{m}$ features are paired with features describing how the model’s internal state changes. In temporal consistency, the action-side $replan\_raw$ features is consistently paired with attention-consistency features. Internal coordination combines distinct properties of the model’s internals, including allocation, head organization, and cross-layer consistency. Attention-attribution Agreement is different: its surviving features are mostly variants of the same attention and embedding gradient relationship and therefore provide less complementary information. This suggests that useful combinations arise from different sources of failure evidence rather than multiple measurements of the same relationship. See Appendix~\ref{app:survivor} for a list of top 10 feature survivors counts across 40 folds.

\textbf{How do complementary features differ across VLA architectures?}
The high-level relationships are shared, but the specific signals that realize them depend on the VLA architecture. The \(\pi\) models rely more heavily on state-related signals, with state accounting for 39\% of survivor slots in \(\pi_0\)-FAST and 24\% in \(\pi_{0.5}\). OpenVLA-OFT instead relies more on camera channels and gradient-based signals. Temporal consistency provides the clearest common structure: $replan\_raw$ survives in every fold for all three models, while the complementary attention signal differs by architecture. Only a small set of patterns, including replanning behavior, attention weights and embedding gradient norm agreement, and head structure, are shared across all three models. 

\begin{figure}
    \centering
    \includegraphics[width=0.9\linewidth]{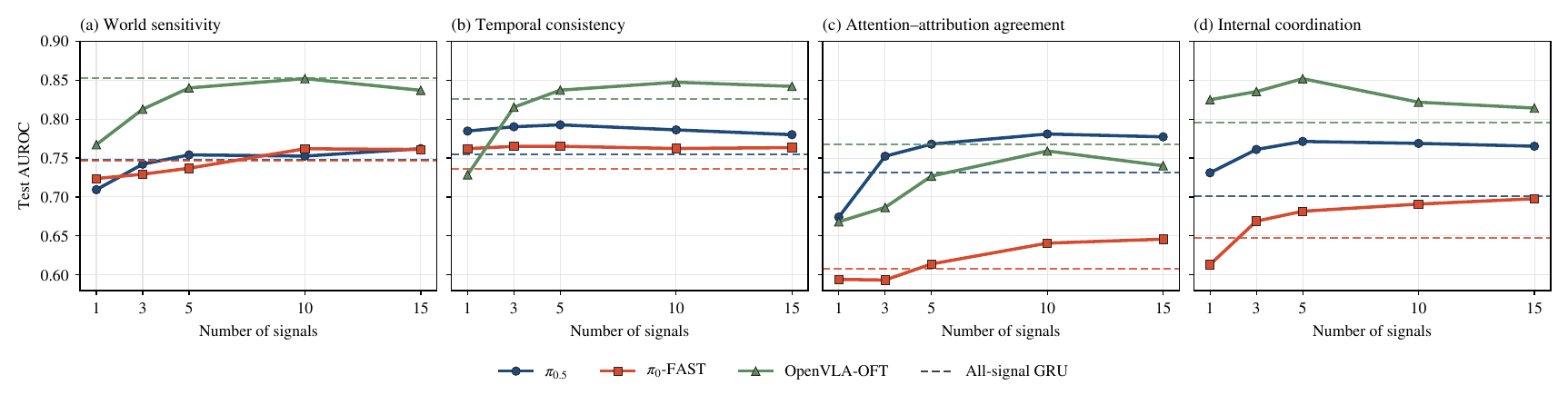}
    \caption{\# of features vs failure prediction performance (AUROC) within each feature category}
    \label{fig:ablation_perf}
\end{figure}

\textbf{How does failure-prediction performance scale with the number of features?}
As shown in Fig.~\ref{fig:ablation_perf}, performance improves quickly with the first few complementary signals and then saturates. Mean task-disjoint test AUROC increases from \(0.715\) with one signal to \(0.746\) with three, \(0.762\) with five, and \(0.769\) with ten, before slightly decreasing to \(0.766\) with fifteen. The marginal gain therefore shrinks from \(+0.031\) for 1 to 3 signals to \(+0.016\) for 3 to 5 and \(+0.007\) for 5 to 10. In 11 of 12 model-category chains, performance is already within 0.01 of its peak using at most eight signals. Small backward-eliminated sets also outperform the all-signal GRU in most cases. 

\newpage
\section{Baseline Implementation}
\label{app:baselines}

All baselines consume signals recorded during the same policy rollouts used to evaluate our proposed models, so the comparison isolates the failure predictor rather than the data. Within a policy family, every method sees identical episode partitions.

\subsection{Comparison of baseline methods}
\label{app:baselines:comparison}
\begin{table*}[h]
\centering
\caption{Comparison of prior failure-prediction methods. \textbf{Failure data}: whether failed rollouts are required for training. \textbf{Test scope}: \emph{Seen-task ID/OOD} denotes the same task identity under in- and out-of-distribution conditions; \emph{Unseen tasks} denotes evaluation on task identities not observed during predictor training; \emph{cross-domain transfer} denotes INSIGHT's real-world $\rightarrow$ LIBERO evaluation using a different policy checkpoint. \textbf{Calibration method} and \textbf{threshold}: how binary decisions are obtained at test time. \textbf{Prediction target}: \emph{episode failure (ever triggered)} means a rollout is counted as failed once any timestep raises an alarm, whereas \emph{step-level} evaluates the current timestep prediction. \textbf{Evaluated policies}: the policy families considered in the original study.}
\label{tab:baseline_setup}

\small
\setlength{\tabcolsep}{3pt}

\begin{tabularx}{\textwidth}{
@{}
l
c
>{\centering\arraybackslash}X
>{\centering\arraybackslash}X
c
>{\centering\arraybackslash}X
>{\centering\arraybackslash}X
@{}
}
\toprule
\textbf{Method}
& \shortstack{\textbf{Failure}\\\textbf{data}}
& \shortstack{\textbf{Test}\\\textbf{scope}}
& \shortstack{\textbf{Calibration}\\\textbf{method}}
& \textbf{Threshold}
& \shortstack{\textbf{Prediction}\\\textbf{target}}
& \shortstack{\textbf{Evaluated}\\\textbf{policies}} \\
\midrule

FAIL-Detect
& No
& Seen-task ID/OOD
& Functional CP
& Time-varying
& \shortstack{Episode failure\\(ever triggered)}
& \shortstack{Diffusion /\\flow policies} \\

\addlinespace

FIPER
& No
& Seen-task ID/OOD
& Functional CP
& Time-varying
& \shortstack{Episode failure\\(ever triggered)}
& \shortstack{Diffusion /\\flow policies} \\

\addlinespace

INSIGHT
& Yes
& \shortstack{Seen-task OOD +\\cross-domain transfer}
& --
& 0.5
& Step-level
& \pizerofast \\

\addlinespace

SAFE
& Yes
& \shortstack{Seen / unseen\\tasks}
& Functional CP
& Time-varying
& \shortstack{Episode failure\\(ever triggered)}
& \shortstack{OpenVLA, $\pi_0$,\\\pizerofast} \\

\bottomrule
\end{tabularx}
\end{table*}

\subsection{Which baselines apply to which policies}
\label{app:baselines:coverage}

Two baselines require a signal that only one policy family exposes, so they cannot be evaluated universally. Table~\ref{tab:baseline_policy_coverage} summarizes coverage and the feature each method uses.

\begin{table}[H]
\centering
\small
\caption{Policy coverage and feature source for each baseline. FAIL-Detect and SAFE apply to all three policies. FIPER requires sampled Cartesian action chunks and INSIGHT requires an autoregressive token distribution, each of which only one policy family provides.}
\label{tab:baseline_policy_coverage}
\begin{tabular}{@{}lccc@{}}
\toprule
& \textbf{$\pi_0$-FAST} & \textbf{$\pi_{0.5}$} & \textbf{OpenVLA-OFT} \\
\midrule
FAIL-Detect (logpZO)
  & \makecell{pooled prefix image\\ tokens + state}
  & \makecell{pooled prefix image\\ tokens + state}
  & \makecell{pooled prefix image\\ tokens + raw state} \\
\addlinespace
SAFE
  & \makecell{last aligned prefix\\ token}
  & \makecell{action-expert suffix\\ hidden state}
  & \makecell{first action-head\\ input position} \\
\addlinespace
FIPER
  & --
  & \makecell{RND embedding +\\ XYZ action-chunk entropy}
  & -- \\
\addlinespace
INSIGHT
  & \makecell{per-token entropy, NLL,\\ Dirichlet aleatoric/epistemic}
  & --
  & -- \\
\bottomrule
\end{tabular}
\end{table}

\textbf{FIPER} scores uncertainty over a batch of sampled Cartesian action chunks. This requires a policy that can be sampled repeatedly at a fixed observation and whose action chunks are expressed in end-effector space; of our three policies only $\pi_{0.5}$ records both.

\textbf{INSIGHT} scores the token-level predictive distribution of an
autoregressive action decoder. $\pi_0$-FAST exposes discrete action tokens autoregressively and therefore exposes the required per-token distribution; $\pi_{0.5}$ and OpenVLA-OFT use continuous action heads, for which the entropy, log-probability and Dirichlet quantities INSIGHT relies on are undefined.

\subsection{FAIL-Detect (logpZO)}
\label{app:baselines:faildetect}

\paragraph{Method.}
FAIL-Detect \citep{FAIL-Detect} frames failure detection as out-of-distribution detection: failures are unlikely under the distribution of successful execution, so a density model fit to successes alone suffices, with no failure data. We use its logpZO score, the best-performing variant in the original work. A flow-matching network $f_\theta$ is trained to transport an observation $O$ to
standard Gaussian noise, and a single forward Euler step from $t=0$ estimates the latent noise $O$ maps to:
\begin{equation}
O_s = O + s\,(Z-O),\quad Z \sim \mathcal{N}(0, I),\ s \sim \mathcal{U}[0,1],
\qquad
\mathcal{L}(\theta) = \mathbb{E}\big\|f_\theta(O_s, s) - (Z-O)\big\|_2^2,
\end{equation}
\begin{equation}
Z_O = O + f_\theta(O, 0), \qquad \mathrm{logpZO}(O) = \|Z_O\|_2^2 .
\end{equation}
A large $\|Z_O\|_2^2$ means the observation does not map into the high-density region of the noise prior and is therefore unlikely under the learned distribution of success.

\paragraph{Observation representation.}
The original method scores the policy's own conditioning vector. We  mean-pool the policy's final prefix hidden states over each active camera's image-token span and concatenates the proprioceptive state, stacked over the current and previous policy call. This yields $4112$ dimensions for $\pi_0$-FAST and $\pi_{0.5}$ and $8208$ for OpenVLA-OFT. For OpenVLA-OFT we concatenate the unnormalized recorded state, since its recorder exposes both raw and normalized state and the raw field is the one this mode is defined against.

\paragraph{Training.}
The score network is a time-conditioned residual MLP (width $512$, depth $4$, sinusoidal time embedding of dimension $128$; $6.6$M parameters), trained with Adam at a constant learning rate $10^{-4}$, batch size $128$, for $500$ epochs, matching the original simulation configuration. It is fit on the successful episodes of the training split only. Input features are standardized per dimension using statistics computed on the training split alone.

\subsection{SAFE}
\label{app:baselines:safe}

\paragraph{Method.}
SAFE \citep{SAFE} is a supervised multitask failure detector operating on a VLA's internal representations. At each policy step it reduces the policy's hidden state to a fixed-dimensional vector and maps the resulting sequence to a scalar failure score with a lightweight recurrent head. Training uses trajectory-level
success and failure labels across many tasks, so no annotation of the failure timestep is required. We evaluate the LSTM variant as our primary baseline.

\paragraph{Architecture and training.}
A single-layer LSTM with hidden dimension $256$ and a linear failure head, run over the full step history, producing one failure probability per policy call. Training minimizes class-balanced binary cross-entropy at every timestep, with failure as the positive class, using Adam for $1000$ epochs at batch size $512$ to match the original implementation.

\paragraph{Policy-specific features.}
SAFE's feature is the internal representation immediately preceding the policy's first action prediction, which is architecture-specific. Our capture points for each policy are listed in Table~\ref{tab:safe_features}.

\begin{table}[H]
\centering
\small
\caption{Policy-specific internal representations used as inputs to SAFE.}
\label{tab:safe_features}
\begin{tabular}{@{}lp{0.60\linewidth}r@{}}
\toprule
\textbf{Policy} & \textbf{SAFE feature} & \textbf{Dim.} \\
\midrule
$\pi_0$-FAST
  & Final aligned VLM-prefix hidden state preceding the first action token & $2048$ \\
\addlinespace
$\pi_{0.5}$
  & Action expert's final hidden state, pooled over the denoising steps and the
    action horizon & $1024$ \\
\addlinespace
OpenVLA-OFT
  & Final prefix hidden state at the position immediately preceding the first
    action-head prediction, validated against the recorded token spans at every
    call & $4096$ \\
\bottomrule
\end{tabular}
\end{table}

\subsection{FIPER}
\label{app:baselines:fiper}

\paragraph{Method.}
FIPER \citep{FIPER} predicts failure from two independent signals and raises an alarm only when both fire. The first is observation novelty, measured by random network distillation (RND) in the policy's observation-embedding space: a predictor network is trained to match a fixed random target on successful rollouts, and its residual error grows on observations unlike those seen in
training. The second is action uncertainty, measured by the entropy of a batch of action chunks sampled at the current observation. Both scores are aggregated over short causal sliding windows and compared against time-varying thresholds, and the two warnings are combined with a logical conjunction.

\paragraph{Observation channel.}
Target and predictor multilayer perceptrons with hidden widths
$(1024, 2048, 4096)$ and a $128$-dimensional output; the predictor adds two further layers of widths $(2048, 1024)$. The score is the unsquared Euclidean distance between predictor and target embeddings. Training uses AdamW (learning rate $10^{-4}$, weight decay $10^{-5}$, $\varepsilon = 10^{-8}$), cosine learning-rate decay, batch size $256$, for $250$ epochs, with a $10\%$ inner holdout of the training episodes used for monitoring.

\paragraph{Action channel.}
At each policy call we sample a batch of action chunks and retain their Cartesian end-effector positions. Treating each step of the prediction horizon separately, each dimension $d$ is partitioned into
$N_d = \lceil (\max_j a_{j,d} - \min_j a_{j,d}) / (\alpha R_d) \rceil$ bins, where $R_d$ is the range of that dimension over the calibration set and $\alpha = 0.03$ is the cell-size factor. A histogram over the resulting product cells gives occupancy probabilities $p_c$, and the action-chunk entropy score is the sum over the horizon of $-\sum_c p_c \log_2 p_c$.

\paragraph{Aggregation and alarm.}
Both channels are summed over causal sliding windows of $25$ policy calls (observation) and $50$ (action). Each channel receives its own conformal threshold curve, calibrated independently on successful episodes as described in Section~\ref{app:baselines:calibration}, and a failure is predicted only when both channels exceed their thresholds at the same policy call.

\subsection{INSIGHT}
\label{app:baselines:insight}

\paragraph{Method.}
INSIGHT \citep{INSIGHT} predicts when a policy should request help from token-level uncertainty signals available at inference time. For each generated action token it extracts four quantities: the entropy of the predictive distribution, the negative log-probability of the selected token, and Dirichlet-based estimates of aleatoric and epistemic uncertainty. A compact transformer models the sequence of per-token features within a policy call and emits a step-level probability that help is needed.

\paragraph{Architecture and training.}
The four-dimensional per-token features are projected to a hidden dimension of $64$ and encoded by a two-layer transformer ($4$ attention heads, feedforward dimension $2048$, dropout $0.1$) with sinusoidal positional encoding and masked attention pooling over valid tokens, followed by a small MLP head producing one logit per policy call. We use INSIGHT's episode-level (weak) supervision setting, in which step logits are pooled into an episode logit with a
temperature-scaled log-sum-exp,
\begin{equation}
\ell_{\text{episode}} \;=\; \tfrac{1}{\lambda}\log \sum_{t} \exp\!\big(\lambda\,\ell_t\big),
\qquad \lambda = 6,
\end{equation}
a smooth approximation to the maximum that implements the multiple-instance assumption that a failed episode contains at least one step needing help. The model is trained end to end with binary cross-entropy against episode outcomes using Adam at learning rate $10^{-4}$ for $30$ epochs.

\paragraph{Thresholding.}
INSIGHT's original evaluation reports its transformer as a plain binary classifier and specifies no threshold-selection procedure. We therefore report it at a fixed threshold of $0.5$ on the step probability, flagging an episode if any step reaches it. For cross-method comparison at a shared operating point we also report INSIGHT under the conformal threshold of Section~\ref{app:baselines:calibration}; we note that in the original work conformal prediction appears as a competing baseline rather than as a calibration of the transformer, so those numbers are our addition and not a reproduction.

\subsection{Threshold calibration}
\label{app:baselines:calibration}

FAIL-Detect, FIPER and SAFE all calibrate time-varying thresholds with the conformal prediction framework. Given per-timestep scores from successful calibration episodes, the set is split into two  groups: the first gives a pointwise mean trajectory $\mu_t$ and a modulation function $\sigma_t$, taken as the pointwise maximum absolute residual after trimming the most extreme episodes; the second gives a scalar band width $h = \mathrm{Quantile}_{1-\alpha}\big(\max_t (s_t - \mu_t)/\sigma_t\big)$. The threshold is $\eta_t = \mu_t + h\,\sigma_t$, and an episode is flagged if its score crosses $\eta_t$ at any policy call. Scores are oriented so that larger values indicate failure, and calibration uses successful episodes only.

For the cumulative scoring protocol the band is recalibrated on cumulative calibration scores. INSIGHT is additionally reported at its fixed $0.5$ threshold as described above.

Under the task-disjoint protocol the calibration and test episodes come from disjoint task identities, so the exchangeability assumption underlying the conformal guarantee does not hold. We report the achieved false-positive rate alongside every threshold-based result so this gap is visible.

\newpage
\section{Baselines Comparison}
\label{app:baseline_comp}

\begin{figure}[H]
    \centering
    \includegraphics[width=1\linewidth]{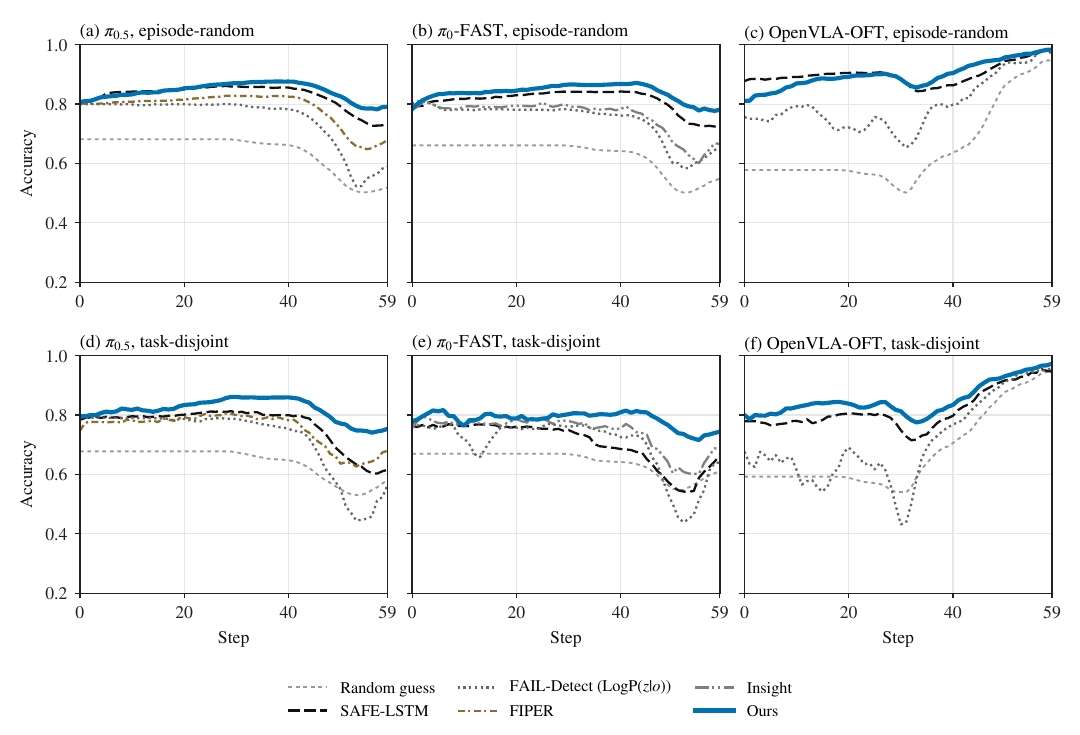}
    \caption{Per-step accuracy is shown for episode-random (top) and task-disjoint (bottom) splits across three VLA families. Most baselines decline when evaluated on unseen tasks, whereas our method retains strong performance across the rollout.}
    \label{fig:baseline_accuracy}
\end{figure}

\begin{figure}[H]
    \centering
    \includegraphics[width=1\linewidth]{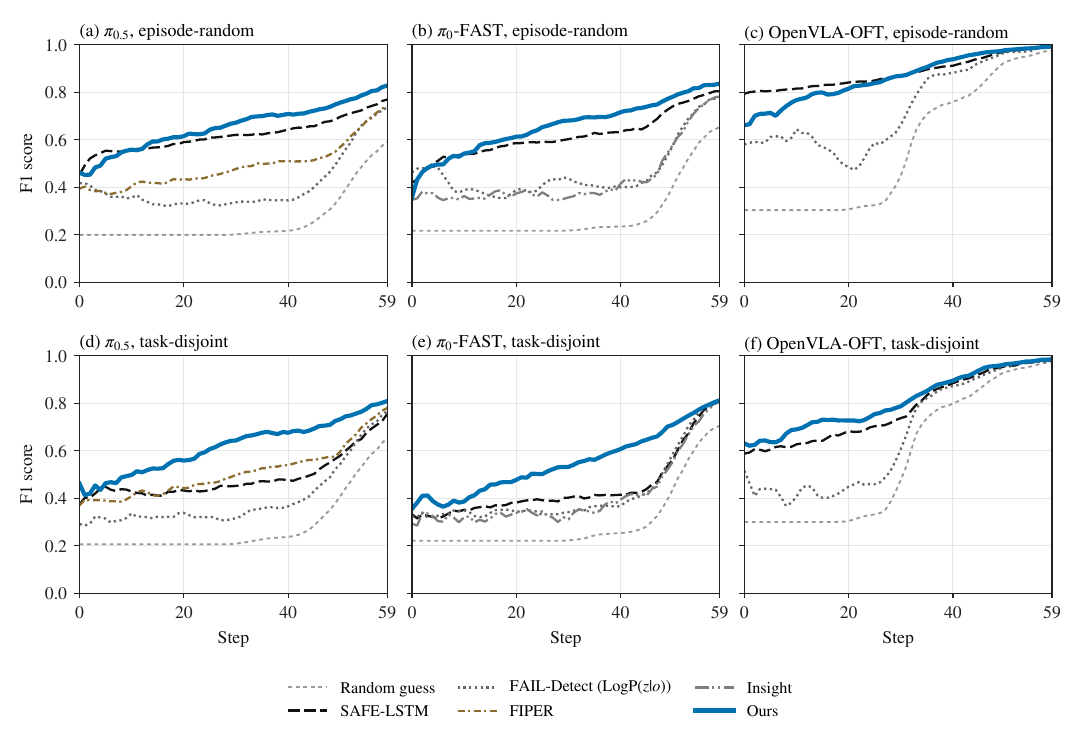}
    \caption{Per-step F1 is shown for episode-random (top) and task-disjoint (bottom) splits across three VLA families. Most baselines decline when evaluated on unseen tasks, whereas our method retains strong performance across the rollout.}
    \label{fig:baseline_f1}
\end{figure}

\begin{figure}[H]
    \centering
    \includegraphics[width=1\linewidth]{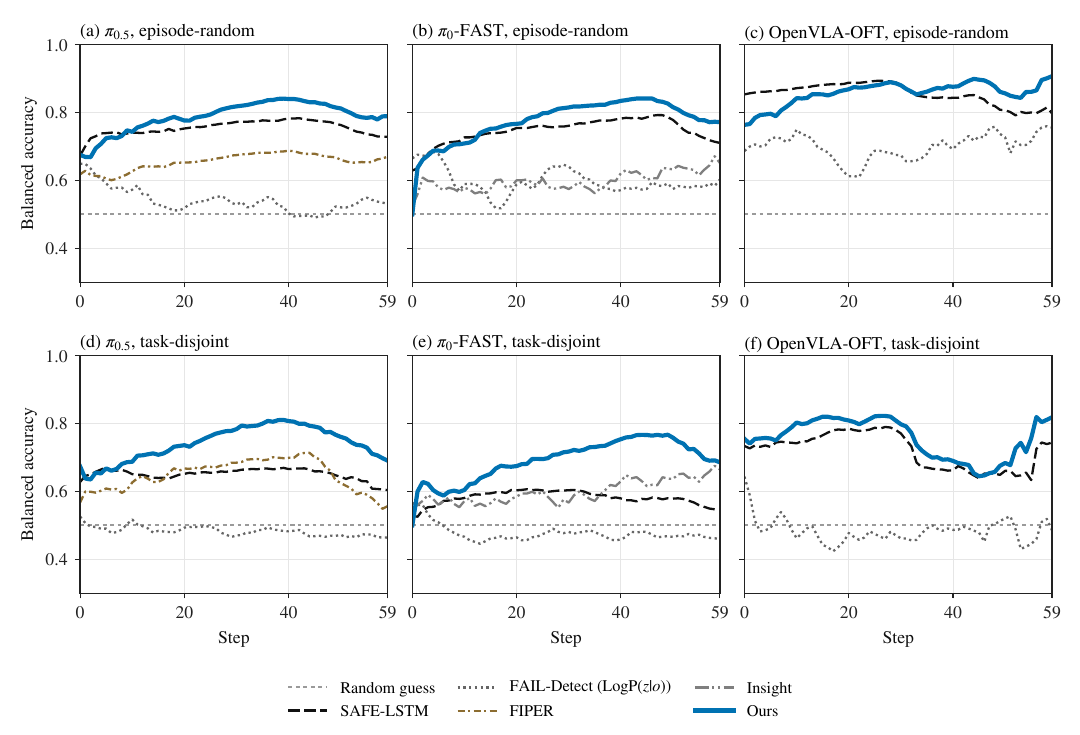}
    \caption{Per-step balanced accuracy is shown for episode-random (top) and task-disjoint (bottom) splits across three VLA families. Most baselines decline when evaluated on unseen tasks, whereas our method retains strong performance across the rollout.}
    \label{fig:baseline_balanced_accuracy}
\end{figure}
\newpage
\section{Ablation Survivor Features}
\label{app:survivor}

\begin{figure}[H]
    \centering
    \includegraphics[width=1\linewidth]{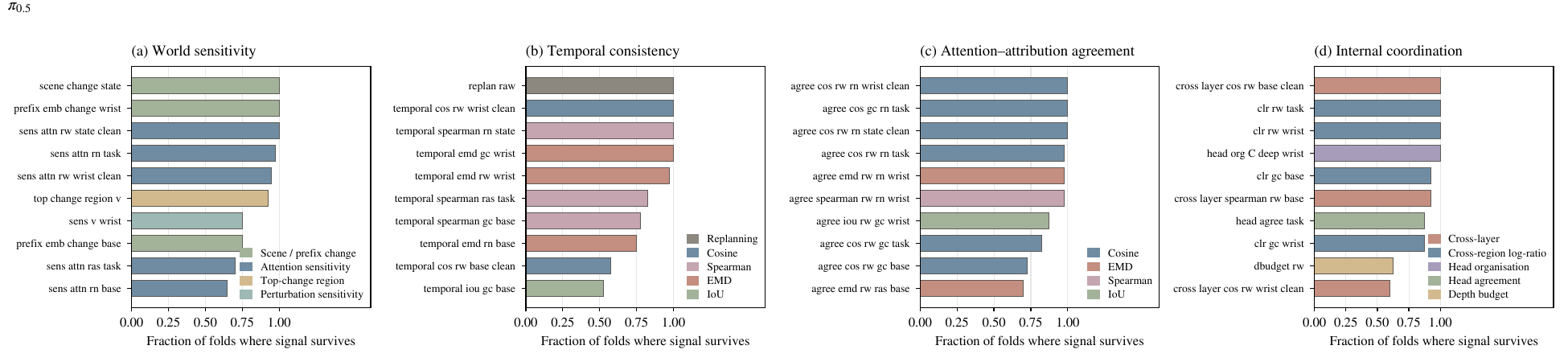}
    \caption{\pizerofive: Complementary signals capture distinct aspects of failure.}
    \label{fig:placeholder}
\end{figure}

\begin{figure}[H]
    \centering
    \includegraphics[width=1\linewidth]{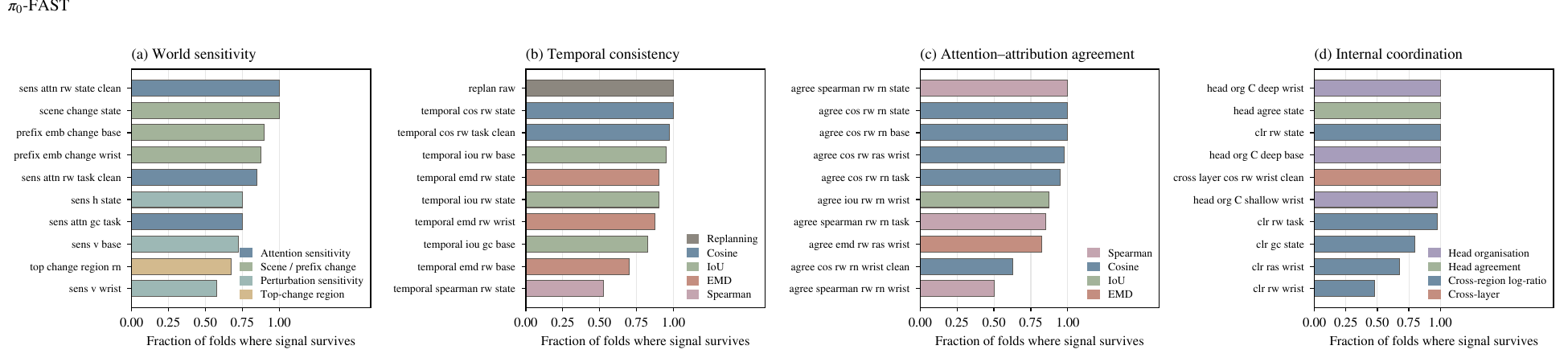}
    \caption{\pizerofast: Complementary signals capture distinct aspects of failure.}
    \label{fig:placeholder}
\end{figure}

\begin{figure}[H]
    \centering
    \includegraphics[width=1\linewidth]{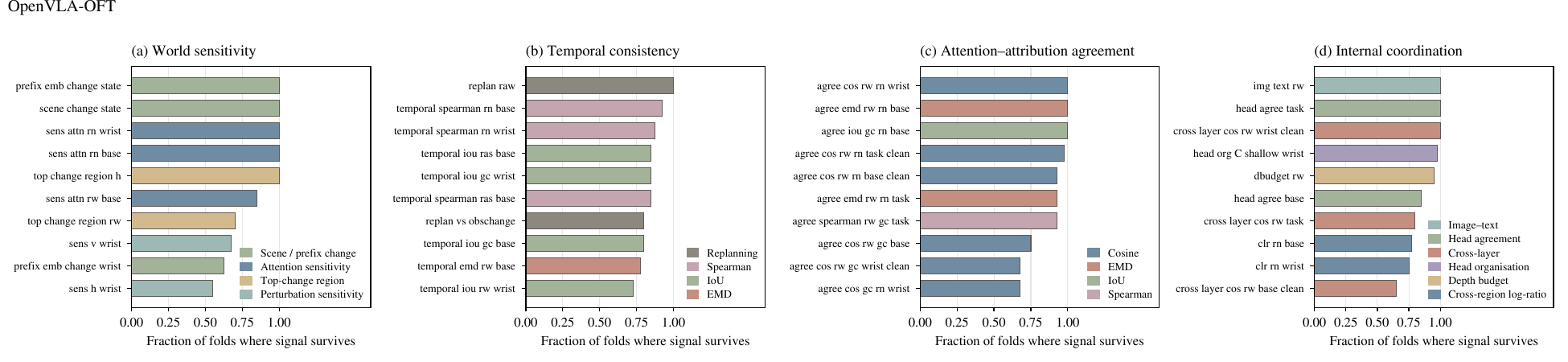}
    \caption{\openvlaoft: Complementary signals capture distinct aspects of failure.}
    \label{fig:placeholder}
\end{figure}
\newpage
\section{Ablation Survivor Performance}
\label{app:survivor_perf}

\begin{figure}[H]
    \centering
    \includegraphics[width=1\linewidth]{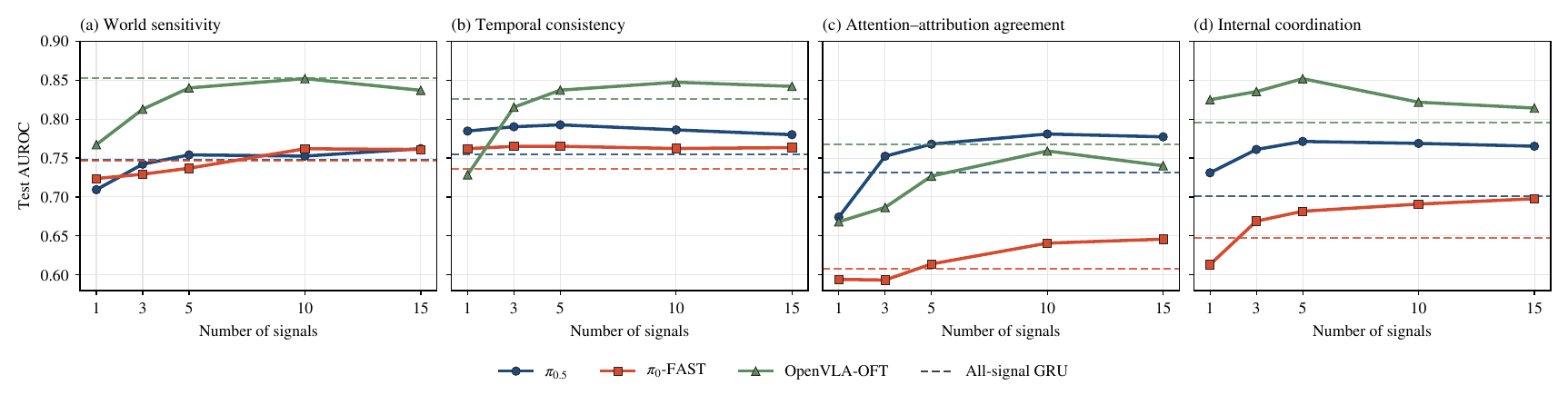}
    \caption{Prediction performance saturates with a small number of signals.}
    \label{fig:placeholder}
\end{figure}

\end{document}